\documentclass[journal]{IEEEtran}
\usepackage{cite}
\usepackage{amsmath,amssymb,amsfonts}
\usepackage{graphicx}
\usepackage{textcomp}
\usepackage{xcolor}
\usepackage{booktabs}
\usepackage{multirow}
\usepackage{url}

\def\BibTeX{{\rm B\kern-.05em{\sc i\kern-.025em b}\kern-.08em
    T\kern-.1667em\lower.7ex\hbox{E}\kern-.125emX}}

\begin{document}

\title{PA-Net: Aligning Periocular Probes to Full-Face Galleries under Severe Occlusion}

\author{
Yoav Sabag and Oren Dinai%
\thanks{Yoav Sabag and Oren Dinai are with the Department of Software Engineering,
Afeka Academic College of Engineering, Tel Aviv, Israel
(e-mail: yoavsabag.research@gmail.com; oren.dinai@gmail.com).}%
\thanks{Corresponding author: Yoav Sabag.}%
\thanks{This work has been submitted to the IEEE for possible publication.
Copyright may be transferred without notice, after which this version
may no longer be accessible.}
}

\maketitle

\begin{abstract}
Modern face recognition systems are optimized to perform strongly on full-face benchmarks but degrade under severe intentional occlusion, where only the periocular region remains visible. Existing masked-face recognition methods mainly address moderate occlusions, such as surgical masks, and often retain substantial facial context. This paper studies a stricter partial-to-full recognition setting in which zero-padded eye-region probes are matched against a gallery of full-face images. We introduce the Periocular Alignment Network (PA-Net), a cross-architecture teacher--student framework that aligns partial-face embeddings with a full-face identity space. A frozen iResNet full-face teacher defines the target embedding distribution, while a Swin-Transformer student encodes zero-padded periocular inputs across progressively reduced ROI ratios. The student is trained using a symmetric cross-domain InfoNCE objective, to match corresponding partial/full-face pairs while separating in-batch non-matching identities. Experiments on large-scale face-recognition data and standard benchmarks demonstrate that PA-Net achieves robust partial-to-full recognition under severe occlusion, reaching 99.6\% verification accuracy on LFW using a zero-padded periocular ROI ratio of 0.15. Additional ROI-sweep, demographic, architecture-ablation, alignment-loss, and open-set analyses further support the effectiveness and robustness of the proposed cross-domain alignment framework.
\end{abstract}

\begin{IEEEkeywords}
face recognition, partial-face recognition, periocular recognition, knowledge distillation, cross-domain alignment, occlusion
\end{IEEEkeywords}

\section{Introduction}\label{introduction}

Face recognition has witnessed remarkable progress in recent years due to large-scale training datasets, deep neural network architectures, and discriminative embedding-learning objectives. Under controlled full-face conditions, state-of-the-art systems achieve near-saturated performance on standard verification benchmarks. However, despite these advances, robust recognition under severe facial occlusion remains an open and practically important problem.

The key challenge in severely occluded face recognition is how to learn identity-discriminative representations when most global facial cues are unavailable. Conventional full-face recognition models are optimized for holistic facial structure and typically assume that the probe and gallery images contain comparable visual information. This assumption breaks down in surveillance-oriented scenarios where a probe image may contain only a narrow periocular region, while the enrolled gallery consists of standard full-face images. In such cases, the model must identify a subject using only limited cues from the eyes, eyebrows, and surrounding periocular texture, without access to the nose, mouth, jawline, or global face geometry.

Recent studies have attempted to address partial occlusion through masked-face recognition, attention-based partial-face recognition, reconstruction-based de-occlusion, and face--periocular embedding alignment. While these methods improve robustness under occlusion, many of them focus on moderate mask overlays, rely on shared-architecture encoders, or retain substantial facial context. In contrast, the setting studied in this work is more restrictive: the partial-face probe is generated by zero-padding all pixels outside a progressively reduced eye-region ROI and is matched directly against a full-face gallery.

To address this problem, we propose the Periocular Alignment Network (PA-Net), a cross-architecture teacher--student framework for partial-to-full face recognition under severe occlusion. A frozen iResNet full-face teacher defines the target identity space, while a Swin-Transformer student \cite{liu2021swin} encodes zero-padded periocular inputs. The student is trained using a symmetric cross-domain InfoNCE objective, inspired by CLIP-style contrastive alignment, which encourages each partial-face embedding to match its corresponding full-face teacher embedding more strongly than in-batch non-matching identities.

The main contributions of this paper are summarized as follows:
\begin{itemize}
    \item We introduce PA-Net, a cross-architecture teacher--student framework that aligns zero-padded periocular embeddings from a Swin-Transformer student with full-face identity embeddings from a frozen iResNet teacher.
    
    \item We define a controlled partial-to-full recognition protocol based on progressively reduced ROI ratios, enabling systematic analysis of recognition performance as global facial geometry is removed.
    
    \item We provide extensive evaluation across standard verification benchmarks, ROI sensitivity, demographic disaggregation, architecture and alignment-loss ablations, and open-set identification.
\end{itemize}

\section{Related Work}\label{related-work}

Deep face recognition has advanced substantially through discriminative representation learning, large-scale datasets, and improved network architectures \cite{wang2021survey}. FaceNet \cite{schroff2015facenet} established the use of triplet loss to learn identity-discriminative embeddings, while SphereFace \cite{liu2017sphereface} and ArcFace \cite{deng2019arcface} introduced angular-margin objectives that improve inter-class separation. Scalable training approaches such as Partial FC \cite{an2021partialfc} further enabled recognition models to learn from large numbers of identities. Despite these advances, models trained primarily on full-face images often experience substantial performance degradation when facial regions are occluded, particularly when identity-related information is restricted to the periocular area.

\textbf{Face Recognition under Occlusion:} Existing approaches address different levels of facial visibility and recognition protocols. Conventional masked-face recognition typically considers surgical masks that obscure the lower face while preserving the eyes, eyebrows, forehead, and portions of the upper cheeks. The Masked Face Recognition Challenge \cite{deng2021masked} highlighted the difficulty of matching masked and unmasked faces, motivating approaches that improve robustness to these occlusions. FocusFace, proposed by Neto et al. \cite{neto2021focusface}, combines identity recognition and mask detection within a multi-task learning framework using contrastive supervision and embedding consistency. Huber et al. \cite{huber2021maskinv} introduced MaskInv, which employs template-level knowledge distillation to encourage masked-face embeddings to resemble their unmasked counterparts. An alternative approach, \emph{Look Through Masks} by Li et al. \cite{li2020lookthroughmasks}, incorporates generative face completion and structural knowledge distillation to preserve identity information. Although these methods address recognition under incomplete facial visibility, conventional mask overlays generally retain more facial context than a narrow periocular-only observation. Moreover, reconstruction-based methods introduce an additional image-completion stage that is not required by direct embedding-alignment approaches.

For more severe or irregular occlusions, attention-based methods seek to emphasize visible identity-discriminative regions. H{\"o}rmann et al. \cite{hormann2021partialface} proposed attention-based partial-face recognition using attentional pooling to aggregate informative facial features under occlusion. Their work supports the importance of region-aware representations when holistic facial information is unavailable. However, learning robust features from visible regions and ensuring that those features can be matched against an existing full-face gallery are distinct challenges. The latter requires explicit consideration of the representation gap between partial-face probes and full-face enrollment images.

\textbf{Face--Periocular Cross-Modal Recognition:} A closely related research direction investigates the alignment of face and periocular representations for cross-modal identification. Tiong et al. \cite{tiong2023fpci} formulated face--periocular cross-identification and introduced a Hybrid Attention Vision Transformer with a cross-face--periocular contrastive objective. Their framework supports matching between facial and periocular modalities by learning discriminative representations in a shared embedding space. Ng et al. \cite{ng2024selfattentive} further investigated conditioned face and periocular biometrics through self-attentive contrastive learning, supporting flexible intra-modal and inter-modal matching. These studies establish that face--periocular embedding alignment is a viable approach to cross-modal biometric recognition.

More recently, Ng and Teoh \cite{ng2025attention} proposed AELNet, an attention-aware ensemble framework for face--periocular cross-modality matching. AELNet combines a shared-parameter attention-aware encoder with multiple classifier heads, using complementary embedding and sampling strategies to improve joint representations without requiring a specialized cross-modal alignment loss. Ng et al. \cite{ng2025flexible} extended the study of face--periocular interoperability to protected biometric templates through FSB-HashNet, which combines modality-invariant feature extraction with adversarial hashing for intra-modal and cross-modal recognition. These methods demonstrate the feasibility of learning interoperable face and periocular representations. However, their common representations are learned within the proposed systems, rather than explicitly adapting a separate periocular encoder to an unchanged embedding space produced by a pre-existing full-face recognition model.

\textbf{Face-Conditioned Periocular Learning and Knowledge Distillation:} Knowledge distillation provides another mechanism for transferring identity information from full-face representations to models operating on restricted facial regions. MaskInv \cite{huber2021maskinv} demonstrates that a teacher can guide masked-face representations toward unmasked templates, while Jung et al. \cite{jung2024consistentkd} proposed consistent knowledge distillation for periocular embedding learning, transferring face-derived identity information through consistency-based supervision. These approaches establish an important precedent for using full-face recognition models to supervise representations extracted from less informative observations.

Recent work has developed this direction further. Hwang and Teoh \cite{hwang2026faceconditioning} introduced the Conditional Periocular Masked AutoEncoder (CPMAE), which conditions periocular representation learning on unmasked facial embeddings. CPMAE combines Conditional Feature Alignment, asymmetrical progressive masking, masked-token reconstruction, and identity supervision. The progressive masking strategy improves robustness to increasing occlusion within the periocular input, while facial information guides representation learning during training. Although CPMAE explicitly aligns periocular features with face-derived information, its principal objective is to obtain a discriminative standalone periocular encoder. Its progressive token-masking strategy also differs from removing all information outside a fixed, narrow eye-centered region.

Contrastive alignment has likewise been explored in recent face-conditioned periocular recognition. Fong et al. \cite{fong2026multianchor} proposed Multi-Anchor Conditional Periocular Embedding (MACPE), which incorporates facial and textual information through learnable anchors and cross-attention. Its training objective combines identity classification, symmetric InfoNCE, and a pulling regularizer to align periocular, facial, and textual representations while preserving discriminative periocular features. This work is particularly relevant because it demonstrates the use of symmetric contrastive learning for face-conditioned periocular representations. However, MACPE uses the auxiliary modalities during training and retains a periocular encoder for periocular-to-periocular recognition at inference, rather than matching periocular probes directly against fixed full-face gallery embeddings.

\textbf{Cross-Model Embedding Compatibility:} Beyond differences in visible facial information, recognition systems may also face incompatibilities between embeddings produced by heterogeneous architectures. Kim et al. \cite{kim2026crossmodel} investigated cross-model face recognition through Guided Alignment Mutual Decoupled Distillation, combining guided embedding alignment and distillation to improve interoperability between face-recognition models. This direction is complementary to face--periocular alignment because it addresses representation incompatibility arising from differences between recognition encoders. However, its primary setting concerns cross-model face recognition rather than recognition from severely restricted periocular observations.

\textbf{Positioning of PA-Net:} The reviewed literature demonstrates that occlusion-aware attention, face-conditioned periocular learning, teacher--student distillation, contrastive alignment, and cross-modal matching have all been investigated previously. PA-Net builds on these directions while focusing on a specific partial-to-full recognition setting: a narrow, zero-padded periocular probe must be matched directly against a gallery represented by an existing full-face encoder. Unlike approaches that jointly learn a shared face--periocular representation or primarily optimize periocular-to-periocular recognition, PA-Net freezes the full-face iResNet teacher and trains a separate Swin-Transformer student \cite{liu2021swin} to produce compatible embeddings using symmetric cross-domain InfoNCE. Unlike reconstruction-based approaches, it does not attempt to recover the missing facial regions. Its distinguishing focus is therefore the combination of severe, controlled periocular restriction, cross-architecture teacher--student alignment, and direct compatibility with unchanged full-face gallery representations. The progressive reduction of the visible eye-region ratio further enables systematic evaluation of how recognition performance changes as global facial information is removed.

\section{Data Description}\label{data-description}

\subsection{Training Dataset}

The training data is derived from Glint360K, a large-scale face-recognition dataset with high identity diversity and substantial variation in pose, illumination, and image quality. Due to computational and time constraints, most controlled experiments were conducted on a subset containing 36K training identities and 9K disjoint validation identities. For each identity, a minimum of 5 and a maximum of 10 images were retained, resulting in approximately 335K training images and 85K validation images.  

All splits were performed at the identity level to prevent identity leakage. The same identity split was preserved across all ROI configurations, ensuring that performance differences across ROI ratios reflect the effect of visible facial information rather than changes in dataset composition.

For the final validation experiment, the proposed model was trained on the full available Glint360K training set and evaluated on standard face-recognition benchmarks, including LFW, CALFW, CPLFW, AgeDB-30, CFP-FF, and CFP-FP. This final evaluation was used to assess the generalization capability of the proposed partial-to-full alignment framework beyond the controlled subset experiments.

\subsection{Full-Face and Partial-Face Input Construction}

For each aligned \(112 \times 112\) face image, two image representations are constructed. The first is the original full-face image, which is used by the teacher encoder and represents the gallery domain. The second is a zero-padded partial-face image, which is used by the student encoder and represents the probe domain.

To generate the partial-face input, the eye region is localized using the InsightFace \texttt{buffalo\_l} keypoint detector. Based on the detected eye landmarks, a rectangular periocular region of interest (ROI) is defined for each experiment according to the selected ROI ratio. Pixels inside the selected ROI are preserved, while all pixels outside the ROI are replaced with black zero-padding.

This preprocessing strategy preserves the original \(112 \times 112\) input resolution without resizing or geometrically distorting the visible periocular region. As a result, the student receives an input image that contains only the retained eye-region band, while global facial cues such as the nose, mouth, jawline, and most of the face contour are removed. This creates a stricter occlusion protocol than synthetic mask overlays, since the hidden regions are completely removed rather than merely covered.

\subsection{ROI Ratios}

\begin{figure}[!t]
  \centering
  \includegraphics[width=\columnwidth]{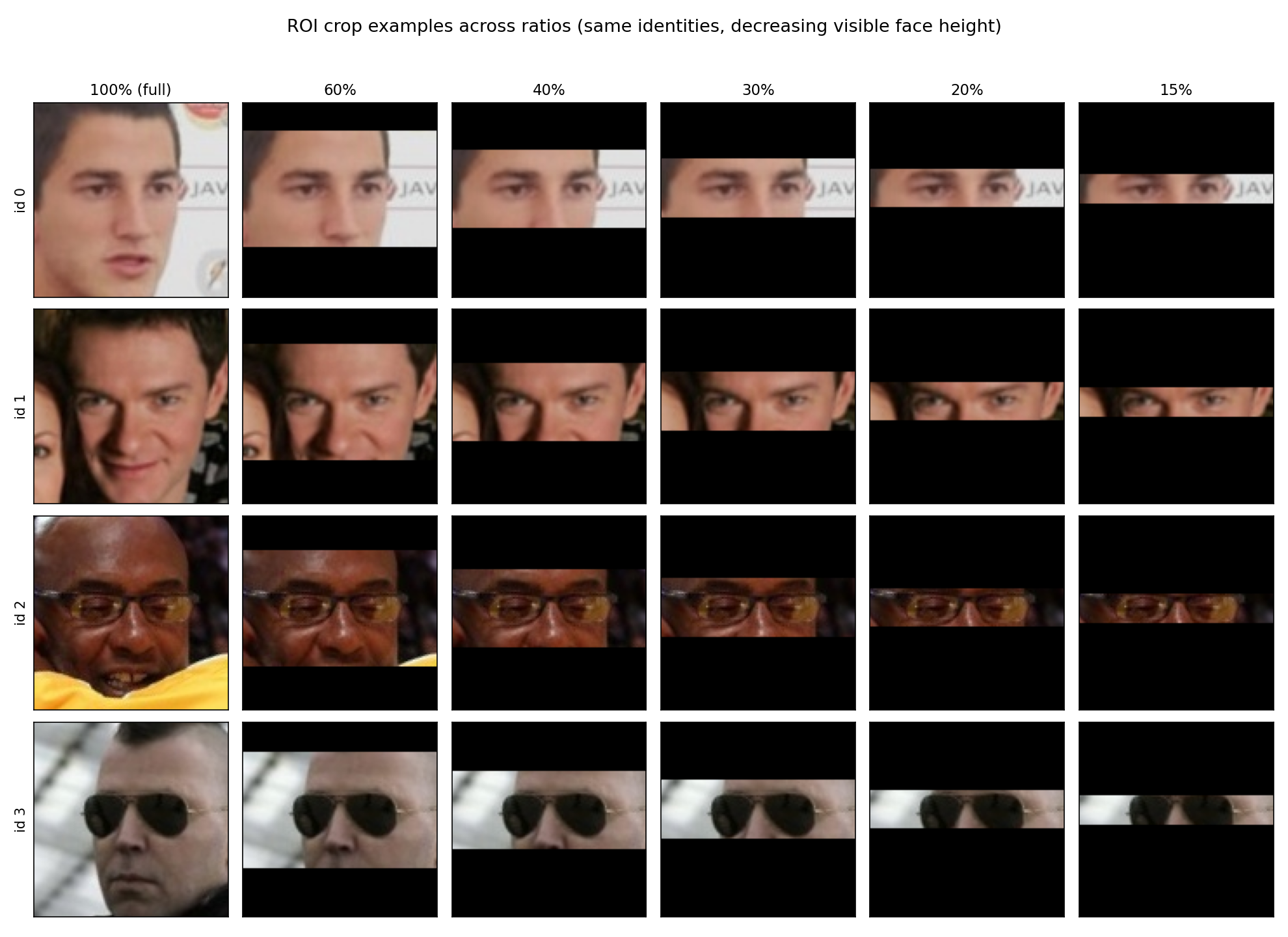}
  \caption{ROI ratio visualization.}
  \label{fig:roi_visualization}
\end{figure}

To evaluate recognition performance under progressively increasing occlusion, partial-face images are generated using six ROI ratios:
\[
r \in \{1.0, 0.6, 0.4, 0.3, 0.2, 0.15\}.
\]
An ROI ratio of \(1.0\) corresponds to the full aligned face, while smaller ratios progressively restrict the visible region around the eyes. The most severe setting, \(r=0.15\), retains only a narrow periocular band and zero-pads the rest of the image. Visual examples of the ROI construction process are shown in Figure~\ref{fig:roi_visualization}. This controlled ROI protocol allows the model to be evaluated under a stricter setting than synthetic mask overlays, since the hidden regions are removed entirely rather than visually covered.

\section{Method}
\label{sec:method}

\subsection{PA-Net Architecture}

\begin{figure}[!t]
  \centering
  \includegraphics[width=\columnwidth]{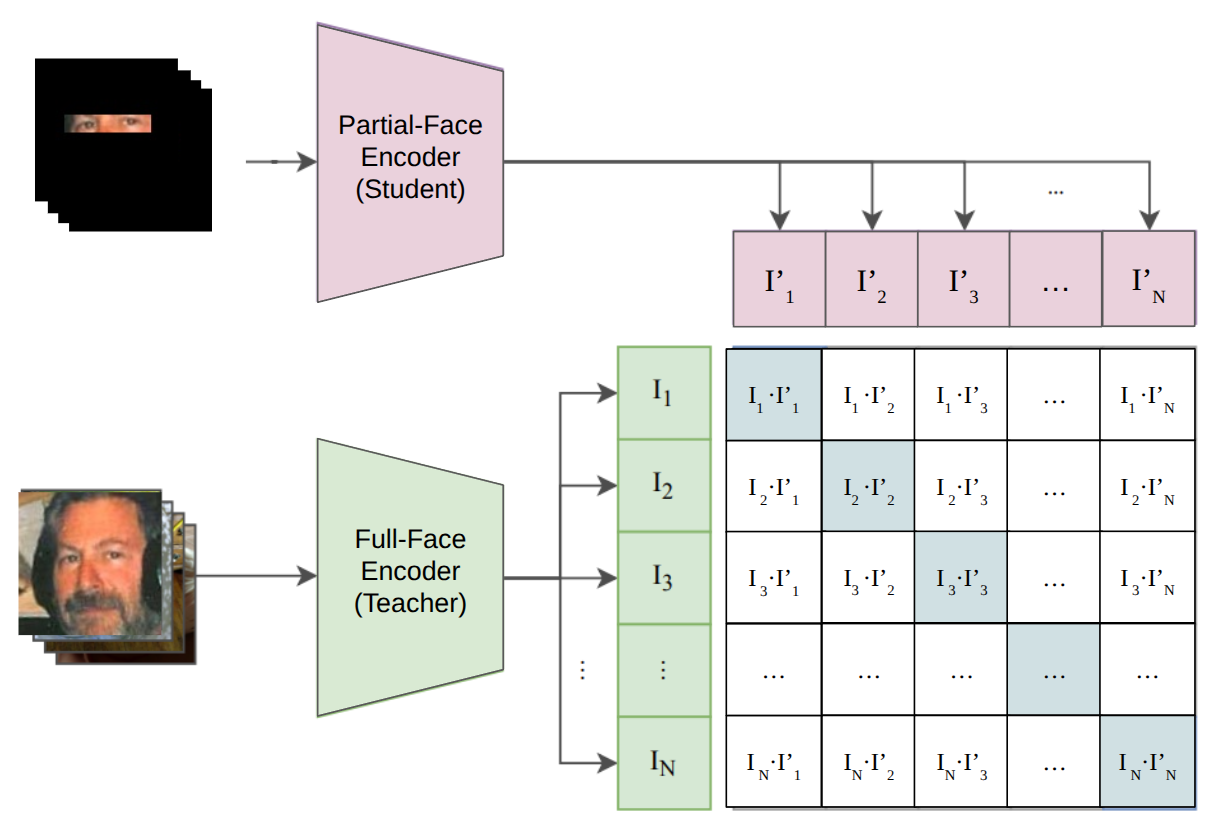}
  \caption[CLIP training framework]{CLIP-style teacher–student framework for partial-face to full-face embedding alignment using a pairwise similarity matrix.}
  \label{fig:clip-framework}
\end{figure}

PA-Net aligns severely restricted periocular observations with an existing
full-face identity embedding space. As illustrated in
Fig.~\ref{fig:clip-framework}, a frozen iResNet-50 teacher $F_T$ encodes
full-face images, while a Swin-Base student $F_S$ encodes zero-padded
periocular inputs. Both networks produce 512-dimensional
$\ell_2$-normalized embeddings,

\[
z_i^T =
\frac{F_T(x_i^f)}{\|F_T(x_i^f)\|_2},
\qquad
z_i^S =
\frac{F_S(x_i^p)}{\|F_S(x_i^p)\|_2}.
\]

The teacher remains fixed during training and defines the target identity
space. The student is optimized so that a partial-face observation can be
compared directly with a full-face gallery representation using cosine
similarity. Positive training pairs share the same identity but may
correspond to different image instances.

\subsection{Cross-Domain Alignment Objective}

For a mini-batch of $N$ matched partial/full-face pairs, we define the cross-domain similarity matrix as 

\[
s_{ij} = {z}_i^{S} \cdot {z}_j^{T}.
\]

The student is trained using a symmetric InfoNCE objective,

\begin{equation}
\begin{aligned}
\mathcal{L}_{\mathrm{PA}}
&= -\frac{1}{2N}\sum_{i=1}^{N}\Bigg[
\log\frac{\exp\!\left(s_{ii}/\tau\right)}{\sum_{j=1}^{N}\exp\!\left(s_{ij}/\tau\right)}\\
&\qquad\quad+\log\frac{\exp\!\left(s_{ii}/\tau\right)}{\sum_{j=1}^{N}\exp\!\left(s_{ji}/\tau\right)}
\Bigg].
\end{aligned}
\end{equation}

where $\tau$ is the temperature parameter. The two terms respectively
align partial-face embeddings to full-face embeddings and full-face
embeddings to partial-face embeddings, while non-matching identities in
the mini-batch act as negatives.

\subsection{Inference}

At inference time, full-face gallery images are encoded by the frozen
teacher and zero-padded periocular probes by the student. Since both
representations are $\ell_2$-normalized, identity similarity is computed
directly using cosine similarity,

\[
\mathrm{score}(i,j)=z_i^S \cdot z_j^T.
\]

\section{Experiments}
\label{sec:experiments}

\subsection{Experimental Setup}

PA-Net is evaluated in two training regimes. The main Swin-Base model used
for the headline benchmark results is trained on the full Glint360K dataset.
In contrast, the controlled ROI-sensitivity, architecture-ablation, and
alignment-loss experiments use separately trained models on the controlled
subset described in Section~\ref{data-description}. The zero-shot iResNet-50
teacher is the only model in these controlled comparisons that was pretrained
on the full Glint360K dataset.

We use a publicly released InsightFace iResNet-50 checkpoint pretrained on Glint360K with ArcFace and Partial FC as the frozen full-face teacher during PA-Net training. The student is optimized with AdamW using an initial learning rate of
$3\times10^{-4}$, weight decay $0.1$, batch size $576$, and a polynomial learning-rate schedule for 20 epochs, including four warm-up epochs. Training uses FP16 mixed precision on a single NVIDIA RTX A6000 GPU. Unless otherwise stated, the InfoNCE temperature is set to $\tau=0.07$.

All faces are aligned to $112\times112$ pixels. Partial inputs are generated
by preserving an eye-centered horizontal ROI and zero-padding all pixels
outside it. We evaluate ROI ratios
$r\in\{1.0,0.6,0.4,0.3,0.2,0.15\}$, where $r$ denotes the visible fraction
of the aligned image height. The main benchmark evaluation uses $r=0.15$.

\subsection{Evaluation Protocol}

We evaluate on LFW, CALFW, CPLFW, AgeDB-30, CFP-FF, and CFP-FP, with RFW
used for demographic analysis. Three verification settings are considered:
Full$\leftrightarrow$Full, where both images are encoded by the teacher;
Partial$\rightarrow$Full, where a partial probe is encoded by the student
and matched against a full-face teacher embedding; and
Partial$\leftrightarrow$Partial, where both images are encoded by the student.

All embeddings are $\ell_2$-normalized and compared using cosine similarity.
Verification performance is reported as accuracy. Open-set identification is evaluated using threshold-based accuracy, detection and identification rate (DIR), Rank-1 accuracy, and false accept rate (FAR).

\subsection{Additional Analyses}

ROI sensitivity is evaluated by progressively reducing the visible periocular
region. Architecture ablation compares multiple student backbones under the
same cross-domain alignment protocol. Both analyses use models trained on the
same 36K-identity subset and are evaluated on LFW, except for the zero-shot
teacher pretrained on the full Glint360K dataset. We additionally report
demographic performance on RFW, computational cost, and open-set identification
results.

\section{Results}
\label{sec:results}

\subsection{Standard Verification and Baseline Comparison}

Table~\ref{tab:standard_benchmarks} summarizes PA-Net verification performance
across six standard face-recognition benchmarks at ROI ratio $r=0.15$.
Results are reported as mean verification accuracy $\pm$ standard deviation
across the 10 evaluation folds. In the Full$\leftrightarrow$Full setting, the
frozen iResNet-50 teacher achieves a mean accuracy of 97.95\%, providing the
full-face reference performance for the proposed framework.

Under the primary Partial$\rightarrow$Full setting, PA-Net achieves 99.65\%
on LFW, 95.48\% on CALFW, 92.10\% on CPLFW, 96.72\% on AgeDB-30, 99.70\%
on CFP-FF, and 98.39\% on CFP-FP, with a mean accuracy of 97.01\%.
Despite retaining only the narrow $r=0.15$ periocular region, this is only
0.94 percentage points below the Full$\leftrightarrow$Full mean accuracy.

The baseline results in Table~\ref{tab:baseline_comparison} are obtained by
evaluating publicly available checkpoints under our protocol, using the same
benchmark pairs, face-alignment procedure, and zero-padded ROI ratio
$r=0.15$. None of these baseline models was trained on zero-padded periocular
inputs.

PA-Net achieves the highest Partial$\rightarrow$Full accuracy across all six
benchmarks. Compared with the zero-shot InsightFace R50 baseline, the gains
are 2.78, 3.36, 10.00, 6.39, 1.84, and 8.26 percentage points on LFW,
CALFW, CPLFW, AgeDB-30, CFP-FF, and CFP-FP, respectively, corresponding to
a 5.44-point improvement in mean accuracy. PA-Net also outperforms MaskInv-HG
across all six benchmarks, with the largest gains observed on CPLFW
(+6.00 percentage points) and CFP-FP (+6.19).

The advantage is preserved in the more restrictive
Partial$\leftrightarrow$Partial setting, where both images retain only the
$r=0.15$ periocular region. PA-Net achieves a mean accuracy of 94.84\%,
compared with 89.86\% for MaskInv-HG, 84.48\% for InsightFace R50, and
82.41\% for ElasticFace-Arc. The largest improvements over the zero-shot R50
baseline occur on CPLFW and CFP-FP, where PA-Net reaches 87.98\% and
95.00\%, compared with 71.15\% and 79.86\%, respectively. Overall, these
results indicate that cross-domain training substantially improves recognition
under severe periocular restriction, particularly under large pose variation.

\begin{table}[!t]
\centering
\caption{PA-Net verification accuracy (\%) across standard face-recognition
benchmarks. Results are reported as mean $\pm$ standard deviation across the
10 evaluation folds. The Full$\leftrightarrow$Full setting uses the frozen
InsightFace iResNet-50 teacher, while Partial$\rightarrow$Full and
Partial$\leftrightarrow$Partial use the PA-Net Swin-Base student with
zero-padded ROI ratio $r=0.15$.}
\label{tab:standard_benchmarks}
\renewcommand{\arraystretch}{1.15}
\begin{tabular}{lccc}
\toprule
\textbf{Benchmark} &
\textbf{Full $\leftrightarrow$ Full} &
\textbf{Partial $\rightarrow$ Full} &
\textbf{Partial $\leftrightarrow$ Partial} \\
\midrule
LFW &
$99.78 \pm 0.27$ &
$\mathbf{99.65 \pm 0.22}$ &
$98.92 \pm 0.41$ \\

CALFW &
$96.17 \pm 1.06$ &
$\mathbf{95.48 \pm 1.18}$ &
$93.87 \pm 0.86$ \\

CPLFW &
$94.13 \pm 1.28$ &
$\mathbf{92.10 \pm 1.50}$ &
$87.98 \pm 2.15$ \\

AgeDB-30 &
$98.35 \pm 0.68$ &
$\mathbf{96.72 \pm 1.20}$ &
$94.17 \pm 1.52$ \\

CFP-FF &
$99.91 \pm 0.17$ &
$\mathbf{99.70 \pm 0.28}$ &
$99.10 \pm 0.51$ \\

CFP-FP &
$99.37 \pm 0.38$ &
$\mathbf{98.39 \pm 0.47}$ &
$95.00 \pm 0.85$ \\
\midrule
\textbf{Mean} &
\textbf{97.95} &
\textbf{97.01} &
\textbf{94.84} \\
\bottomrule
\end{tabular}
\end{table}

\begin{table*}[!t]
\centering
\caption{Comparison with baseline models on standard face-recognition
benchmarks. Public checkpoints are evaluated by us using the same benchmark
pairs, face-alignment procedure, and zero-padded ROI ratio $r=0.15$.
None of the baseline models was trained on zero-padded periocular inputs.
Results are mean verification accuracy $\pm$ standard deviation across the
10 evaluation folds (\%).}
\label{tab:baseline_comparison}
\renewcommand{\arraystretch}{1.08}
\small
\begin{tabular}{llccc}
\toprule
\textbf{Method} &
\textbf{Benchmark} &
\textbf{Full $\leftrightarrow$ Full} &
\textbf{Partial $\rightarrow$ Full} &
\textbf{Partial $\leftrightarrow$ Partial} \\
\midrule

\multirow{7}{*}{ElasticFace-Arc}
& LFW      & $99.80 \pm 0.23$ & $94.73 \pm 0.74$ & $92.07 \pm 1.61$ \\
& CALFW    & $95.90 \pm 1.10$ & $90.97 \pm 1.38$ & $84.38 \pm 0.72$ \\
& CPLFW    & $92.92 \pm 1.37$ & $77.65 \pm 1.46$ & $67.73 \pm 3.04$ \\
& AgeDB-30 & $98.20 \pm 0.69$ & $88.12 \pm 1.48$ & $81.17 \pm 1.96$ \\
& CFP-FF   & $99.90 \pm 0.14$ & $96.34 \pm 1.05$ & $94.37 \pm 1.12$ \\
& CFP-FP   & $98.84 \pm 0.27$ & $86.59 \pm 2.05$ & $74.76 \pm 2.05$ \\
& \textbf{Mean} & \textbf{97.59} & \textbf{89.07} & \textbf{82.41} \\
\midrule

\multirow{7}{*}{MaskInv-HG}
& LFW      & $99.77 \pm 0.21$ & $98.52 \pm 0.45$ & $97.25 \pm 0.74$ \\
& CALFW    & $95.90 \pm 1.01$ & $94.15 \pm 0.69$ & $90.68 \pm 0.71$ \\
& CPLFW    & $92.08 \pm 1.59$ & $86.10 \pm 1.93$ & $79.95 \pm 2.43$ \\
& AgeDB-30 & $97.78 \pm 0.78$ & $93.30 \pm 1.75$ & $88.35 \pm 2.15$ \\
& CFP-FF   & $99.77 \pm 0.33$ & $98.44 \pm 0.68$ & $97.34 \pm 0.78$ \\
& CFP-FP   & $97.64 \pm 0.55$ & $92.20 \pm 1.23$ & $85.56 \pm 1.65$ \\
& \textbf{Mean} & \textbf{97.16} & \textbf{93.78} & \textbf{89.86} \\
\midrule

\multirow{7}{*}{InsightFace (R50)}
& LFW      & $99.78 \pm 0.27$ & $96.87 \pm 0.55$ & $94.68 \pm 0.90$ \\
& CALFW    & $96.17 \pm 1.06$ & $92.12 \pm 1.09$ & $85.13 \pm 1.19$ \\
& CPLFW    & $94.13 \pm 1.28$ & $82.10 \pm 1.57$ & $71.15 \pm 2.98$ \\
& AgeDB-30 & $98.35 \pm 0.68$ & $90.33 \pm 1.67$ & $81.07 \pm 2.11$ \\
& CFP-FF   & $99.91 \pm 0.17$ & $97.86 \pm 0.67$ & $94.97 \pm 0.78$ \\
& CFP-FP   & $99.37 \pm 0.38$ & $90.13 \pm 1.13$ & $79.86 \pm 1.81$ \\
& \textbf{Mean} & \textbf{97.95} & \textbf{91.57} & \textbf{84.48} \\
\bottomrule
\end{tabular}
\end{table*}

\subsection{Demographic Evaluation}

Table~\ref{tab:rfw_results} reports race-disaggregated RFW results at
$r=0.15$. Full$\leftrightarrow$Full accuracy remains high across all groups,
ranging from 98.60\% to 99.48\%. Under restricted visibility,
Partial$\rightarrow$Full accuracy ranges from 92.63\% on the Asian subset to
96.68\% on the Caucasian subset and consistently exceeds
Partial$\leftrightarrow$Partial performance. The performance spread increases
from 0.88 percentage points in Full$\leftrightarrow$Full to 4.05 points in
Partial$\rightarrow$Full, indicating that severe periocular restriction affects
the demographic subsets differently.

\begin{table}[!t]
\centering
\caption{Race-disaggregated verification accuracy (\%) for PA-Net at
ROI ratio $r=0.15$, using a Swin-Base student and an iResNet-50 teacher.
Results are reported as mean $\pm$ standard deviation across the evaluation folds.}
\label{tab:rfw_results}
\renewcommand{\arraystretch}{1.1}
\begin{tabular}{l c c c}
\toprule
\textbf{Race} &
\textbf{Full $\leftrightarrow$ Full} &
\textbf{Partial $\rightarrow$ Full} &
\textbf{Partial $\leftrightarrow$ Partial} \\
\midrule
Asian     & $98.60 \pm 0.23$ & $92.63 \pm 1.01$ & $88.20 \pm 1.17$ \\
Indian    & $98.88 \pm 0.47$ & $93.72 \pm 0.70$ & $88.58 \pm 1.44$ \\
African   & $98.67 \pm 0.40$ & $93.68 \pm 1.19$ & $89.73 \pm 1.02$ \\
Caucasian & $99.48 \pm 0.28$ & $96.68 \pm 0.62$ & $94.03 \pm 0.90$ \\
\bottomrule
\end{tabular}
\end{table}

\subsection{Embedding-Space Visualization}

\begin{figure*}[!t]
    \centering
    \includegraphics[width=\textwidth]{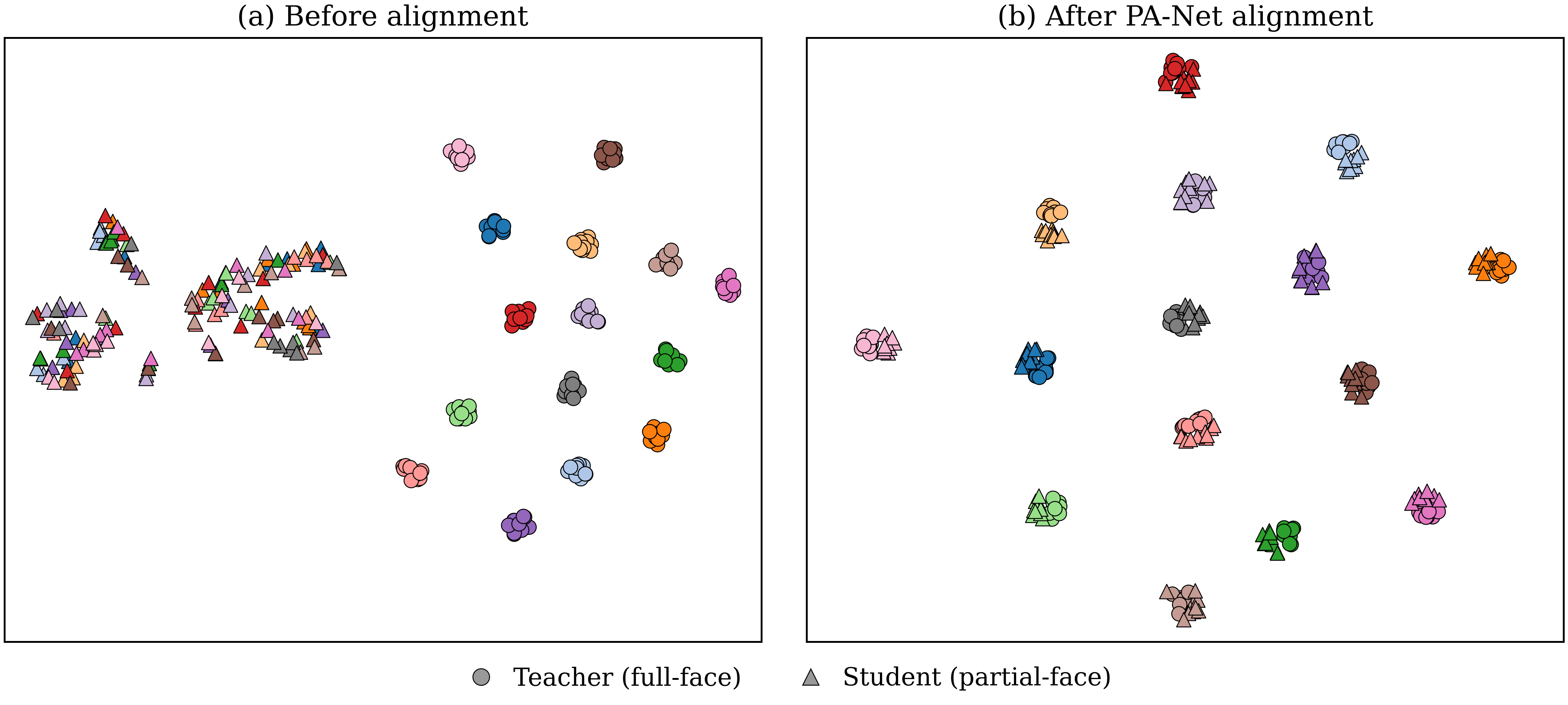}
    \caption{t-SNE visualization of the teacher and student embedding spaces at ROI ratio $r=0.15$. Circles denote full-face embeddings produced by the frozen iResNet-50 teacher, and triangles denote partial-face embeddings produced by the Swin-Base student. Colors indicate identity. (a) Before alignment, student embeddings occupy a space that is largely separated from the teacher embedding space. (b) After PA-Net training, student embeddings move toward the corresponding teacher clusters, illustrating improved cross-domain alignment between partial-face probes and full-face representations.}
    \label{fig:tsne_alignment}
\end{figure*}

Figure~\ref{fig:tsne_alignment} provides a qualitative view of the proposed alignment mechanism. Before training, the student embeddings extracted from zero-padded periocular inputs occupy a space that is largely separated from the teacher full-face embedding space. After training, the student embeddings move closer to the corresponding teacher identity clusters, indicating that PA-Net reduces the cross-domain discrepancy between partial-face probes and full-face gallery representations.

\subsection{ROI and Architecture Analysis}

The ROI-sensitivity and architecture-ablation experiments are controlled subset experiments and are distinct from the main full-Glint360K benchmark evaluation. All student models in these analyses were trained on the same 36K-identity Glint360K subset and evaluated on LFW. The zero-shot iResNet-50 teacher is the only exception, having been pretrained on the full Glint360K dataset.

\begin{figure}[!t]
    \centering
    \includegraphics[width=\columnwidth]{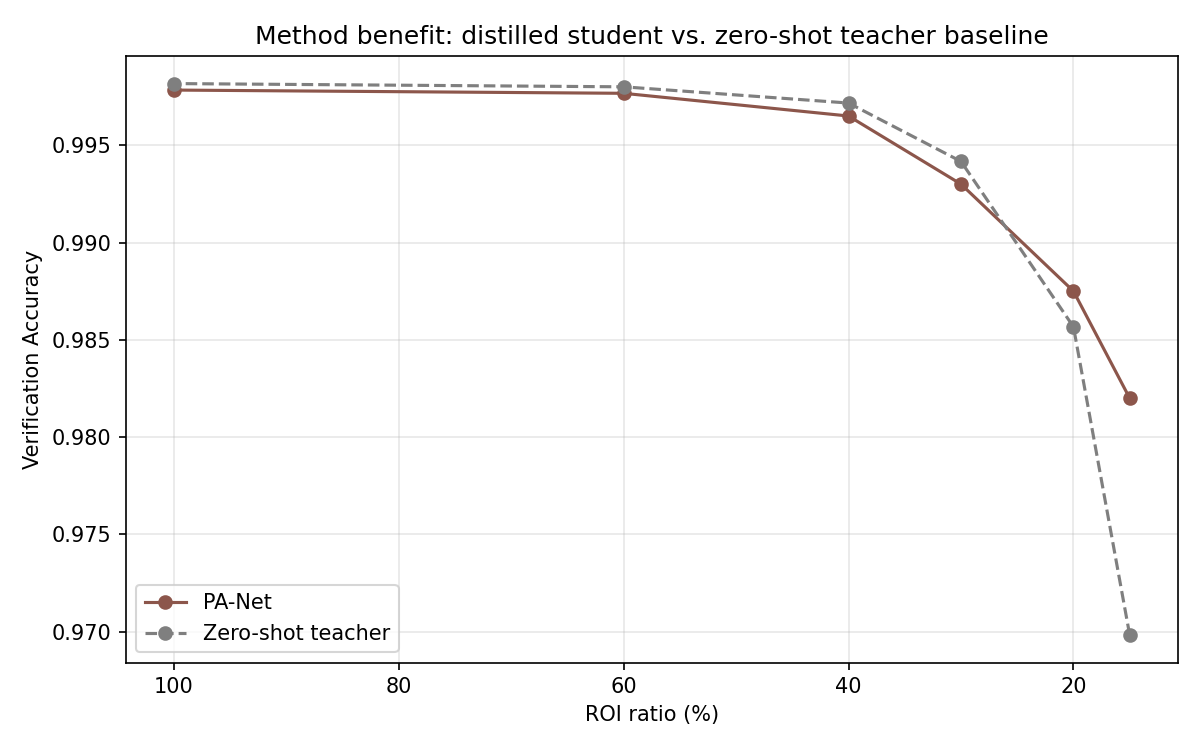}
    \caption{Cross-domain ROI sweep on LFW using a single controlled training
    run for each ROI ratio. The PA-Net Swin-Base student was trained on the
    36K-identity Glint360K subset, while the zero-shot iResNet-50 teacher was
    pretrained on the full Glint360K dataset.}
    \label{fig:cross-domain-roi-sweep}
\end{figure}

Figure~\ref{fig:cross-domain-roi-sweep} shows that the distilled Swin-Base
student and the zero-shot R50 teacher perform similarly when substantial
facial information remains visible. The largest difference occurs at the most
restrictive setting, $r=0.15$, where PA-Net reaches 98.20\% compared with 96.87\% for the zero-shot teacher, a gain of 1.33 percentage points. The
benefit of specialization is therefore most pronounced in the severe
periocular regime.

The ROI-sweep experiment and the loss-ablation experiment were conducted
using independent training runs. At $r=0.15$, the ROI sweep yields 98.20\%
LFW accuracy, while the independent InfoNCE ablation run achieves
$98.08 \pm 0.54$\%. The close agreement between the two runs indicates
that the observed performance is consistent across two independent training runs.

\begin{figure}[!t]
    \centering
    \includegraphics[width=0.9\columnwidth]{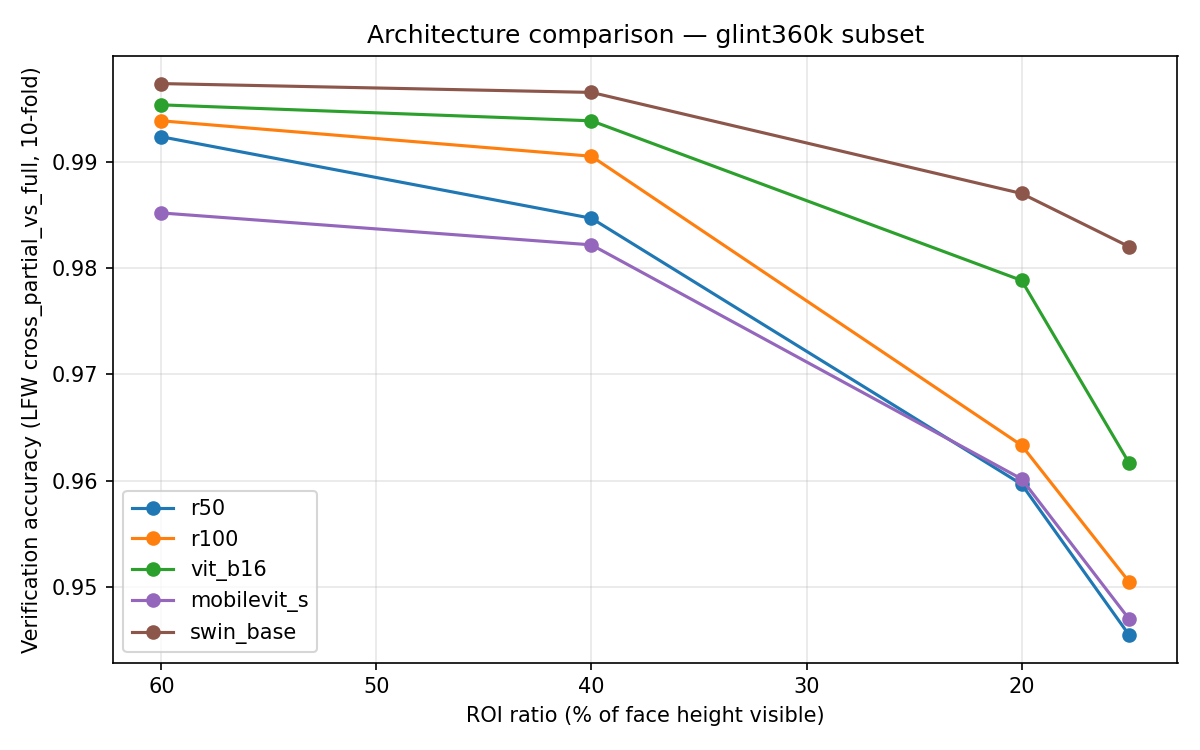}
    \caption{Architecture comparison on LFW using
    Partial$\rightarrow$Full verification across ROI ratios. All student models
    were trained on the same 36K-identity Glint360K subset.}
    \label{fig:architecture-accuracy-comparison}
\end{figure}

Figure~\ref{fig:architecture-accuracy-comparison} shows that student
architecture affects cross-domain alignment performance. All student models
were trained on the same 36K-identity Glint360K subset and evaluated on LFW
under the same Partial$\rightarrow$Full protocol. Swin-Base achieves the
strongest verification accuracy across the evaluated ROI ratios, followed by ViT-B/16 \cite{dosovitskiy2020vit} and ResNet-100 \cite{he2016resnet}, while iResNet-50 and MobileViT-S degrade more strongly under extreme masking. Although the aligned iResNet-50 student is lower than the zero-shot iResNet-50 teacher at $r=0.15$, this comparison is confounded by training scale: the student was trained on the 36K-identity subset, whereas the zero-shot teacher was pretrained on the full Glint360K dataset.

\subsection{Computational Cost}

Table~\ref{tab:computational_cost} compares the computational cost of the
Swin-Base student and the iResNet-50 teacher. The Swin-Base student contains
87.26M parameters compared with 43.59M for iResNet-50 and requires fewer
multiply--accumulate operations at $112\times112$ input resolution
(4.13 versus 6.31 GFLOPs). Despite the lower arithmetic cost, its measured
batch-1 inference latency is higher (8.61 ms versus 3.45 ms). This reflects
the higher execution overhead of the Transformer architecture, including
windowed attention and normalization operations, which are less efficient
than convolutional layers at small batch sizes.

\begin{table}[!t]
\centering
\caption{Computational cost of the PA-Net Swin-Base student and the
iResNet-50 teacher. Latency is measured with batch size 1 on a single
NVIDIA RTX A6000 using FP16 inference and $112\times112$ inputs. GFLOPs
are reported using the multiply--accumulate (MAC) convention.}
\label{tab:computational_cost}
\renewcommand{\arraystretch}{1.1}
\begin{tabular}{lccc}
\toprule
\textbf{Model} &
\textbf{Params (M)} &
\textbf{GFLOPs} &
\textbf{Latency (ms)} \\
\midrule
iResNet-50 & 43.59 & 6.31 & 3.45 \\
Swin-Base  & 87.26 & 4.13 & 8.61 \\
\bottomrule
\end{tabular}
\end{table}


\subsection{Alignment-Loss Ablation}

Table~\ref{tab:loss_ablation} compares the symmetric InfoNCE objective with a mean-squared-error (MSE) alignment loss using the same Swin-Base student, frozen iResNet-50 teacher, 36K-identity Glint360K training subset, and training protocol. We evaluate both objectives at the most restrictive ROI setting, $r=0.15$, on LFW and the more challenging pose-sensitive CPLFW and CFP-FP benchmarks. The loss-ablation models were trained independently from the ROI-sweep runs, which accounts for the small numerical differences observed between the corresponding LFW results.

\begin{table*}[!t]
\centering
\caption{Alignment-loss ablation at ROI ratio $r=0.15$. LFW, CPLFW, and CFP-FP results are Partial$\rightarrow$Full verification accuracies reported as mean $\pm$ standard deviation across the 10 evaluation folds. All aligned Swin-Base models use the same 36K-identity Glint360K training subset and frozen iResNet-50 teacher.}

\label{tab:loss_ablation}
\renewcommand{\arraystretch}{1.1}

\begin{tabular}{lccc}
\toprule
\textbf{Model} & \textbf{LFW Acc. (\%)} & \textbf{CPLFW Acc. (\%)} & \textbf{CFP-FP Acc. (\%)} \\
\midrule

Symmetric InfoNCE (Swin-B) &
$98.08 \pm 0.54$ &
$84.92 \pm 2.25$ &
$90.79 \pm 1.67$ \\

MSE (Swin-B) &
$98.12 \pm 0.48$ &
$84.78 \pm 2.19$ &
$91.53 \pm 1.35$ \\

R50 zero-shot &
$96.87 \pm 0.55$ &
$82.10 \pm 1.57$ &
$90.13 \pm 1.13$ \\

R50 Full$\leftrightarrow$Full &
$99.78 \pm 0.27$ &
$94.13 \pm 1.28$ &
$99.37 \pm 0.38$ \\

\bottomrule
\end{tabular}
\end{table*}

The two alignment losses produce comparable performance across all evaluated settings. On LFW, MSE and symmetric InfoNCE achieve 98.12\% and 98.08\%, respectively, with overlapping standard deviations. Symmetric InfoNCE is marginally higher on CPLFW, whereas MSE is higher on CFP-FP. These results indicate that the main benefit arises from aligning the partial-face student to the frozen full-face embedding space rather than from the specific choice of alignment loss, and that PA-Net is robust to the alignment objective.


\subsection{Open-Set Identification}

The protocol contains 3,000 identities. The gallery consists of 2,000 full-face templates, including 1,000 enrolled identities and 1,000 distractor identities, while the probe set contains 1,000 known partial-face probes and 1,000 unknown probes whose identities are absent from the gallery. The 1,000 known and 1,000 unknown probes are each divided equally into two non-overlapping subsets, A and B, with 500 probes from each group assigned to each subset.

For A$\rightarrow$B, the decision threshold is selected on split A and then applied unchanged to the held-out split B; the procedure is repeated in the reverse direction for B$\rightarrow$A. At the accuracy-optimal operating point, the threshold maximizes open-set identification accuracy on the calibration split. We additionally evaluate low-FAR operating points by calibrating thresholds at FAR $=1\%$ and at a target FAR $=0.1\%$ on the calibration split. For each evaluation draw, the A$\rightarrow$B and B$\rightarrow$A results are averaged, and the final values are reported as mean $\pm$ standard deviation across five independently sampled identity draws.

Table~\ref{tab:open_set_lfw_avg} summarizes the resulting open-set performance. The full-Glint360K Swin-B PA-Net model achieves a closed-set Rank-1 accuracy of $95.3 \pm 0.4$\%, substantially outperforming the zero-shot R50 baseline, which reaches $60.4 \pm 1.0$\%. At the accuracy-optimal operating point, PA-Net achieves $91.9 \pm 0.4$\% accuracy, a DIR of $87.9 \pm 0.6$\%, and a held-out FAR of $4.1 \pm 0.4$\%.

At the low-FAR operating points, PA-Net achieves a DIR of $82.3 \pm 1.0$\% at a target FAR of $1\%$, with a held-out FAR of $1.1 \pm 0.1$\%, and a DIR of $69.4 \pm 2.5$\% at the target FAR $=0.1\%$ operating point, with a held-out FAR of $0.2 \pm 0.1$\%. The zero-shot R50 baseline performs substantially worse, reaching DIR values of $41.4 \pm 2.2$\%, $26.6 \pm 2.1$\%, and $16.6 \pm 1.9$\% at the accuracy-optimal, FAR $=1\%$, and target FAR $=0.1\%$ operating points, respectively.

The full-face R50 reference provides an upper bound, reaching $99.7 \pm 0.1$\% closed-set Rank-1 accuracy and approximately $99\%$ DIR across all operating points. These results indicate that PA-Net substantially improves open-set partial-to-full recognition relative to direct zero-shot matching, while a gap remains relative to full-face recognition. Because each calibration split contains only 500 unknown probes, the target FAR $=0.1\%$ operating point cannot be resolved exactly and should therefore be interpreted with caution.

\begin{table*}[!t]
\centering
\caption{Open-set identification on LFW at ROI ratio $r=0.15$.
For each evaluation draw, A$\rightarrow$B and B$\rightarrow$A results are
averaged before computing the mean $\pm$ standard deviation across five
random identity draws. The accuracy-optimal threshold maximizes open-set
identification accuracy on the calibration split. For the fixed-FAR
operating points, the threshold is calibrated on one split and evaluated
unchanged on the held-out split. All values are reported in percent.}
\label{tab:open_set_lfw_avg}

\footnotesize
\setlength{\tabcolsep}{3.5pt}
\renewcommand{\arraystretch}{1.12}

\begin{tabular}{lcccccccc}
\toprule
&
&
\multicolumn{3}{c}{\textbf{Accuracy-optimal}} &
\multicolumn{2}{c}{\textbf{FAR 1\%}} &
\multicolumn{2}{c}{\textbf{Target FAR 0.1\%}} \\
\cmidrule(lr){3-5}
\cmidrule(lr){6-7}
\cmidrule(lr){8-9}

\textbf{Model} &
\textbf{Rank-1} &
\textbf{Acc.} &
\textbf{DIR} &
\textbf{FAR} &
\textbf{DIR} &
\textbf{Held-out FAR} &
\textbf{DIR} &
\textbf{Held-out FAR} \\
\midrule

Swin-B, full Glint360K &
$95.3 \pm 0.4$ &
$91.9 \pm 0.4$ &
$87.9 \pm 0.6$ &
$4.1 \pm 0.4$ &
$82.3 \pm 1.0$ &
$1.1 \pm 0.1$ &
$69.4 \pm 2.5$ &
$0.2 \pm 0.1$ \\

R50 zero-shot &
$60.4 \pm 1.0$ &
$66.9 \pm 0.8$ &
$41.4 \pm 2.2$ &
$7.7 \pm 1.1$ &
$26.6 \pm 2.1$ &
$1.0 \pm 0.1$ &
$16.6 \pm 1.9$ &
$0.2 \pm 0.1$ \\

R50 full$\leftrightarrow$full &
$99.7 \pm 0.1$ &
$99.5 \pm 0.2$ &
$99.2 \pm 0.2$ &
$0.2 \pm 0.1$ &
$99.5 \pm 0.1$ &
$1.5 \pm 0.6$ &
$99.0 \pm 0.4$ &
$0.5 \pm 0.5$ \\

\bottomrule
\end{tabular}
\end{table*}


\section{Limitations and Future Work}\label{future-work}

Most training configurations were evaluated using a single training run
without repeated random initialization, so the reported results do not fully
characterize variability across training seeds. Performance still degrades as
the visible region shrinks, pose variation remains the hardest condition, and
severe partial visibility widens the performance gap across demographic
groups. Future work will evaluate PA-Net with larger open-set galleries, and
will explore pose-aware alignment and demographic-robust training.


\section{Conclusion}\label{conclusion}

This work introduced PA-Net, a teacher--student cross-domain alignment framework for partial-to-full face recognition under severe periocular occlusion. By aligning a dedicated Swin-Transformer student with a frozen iResNet-50 full-face teacher, PA-Net enables partial-face embeddings to remain compatible with an existing full-face identity space. Experimental results across standard benchmarks and ROI sensitivity analysis demonstrate that the proposed approach preserves strong recognition performance under severe visibility constraints and becomes increasingly beneficial as the visible facial region is reduced. Overall, PA-Net provides an effective framework for extending full-face recognition systems to challenging partial-face scenarios without modifying the existing gallery representation.


\section*{Acknowledgment}

The authors would like to thank Irad Peleg for his helpful discussions,
practical advice, and for suggesting the use of CLIP-style contrastive
alignment as a promising direction for addressing the partial-to-full
face-recognition problem.


\section*{Ethical Considerations}

Partial-face recognition may improve identification under severe occlusion,
but it may also increase the capability of surveillance systems and therefore
raises privacy and misuse concerns. Deployment should be subject to appropriate
legal, privacy, and operational safeguards. In addition, our RFW results show
that severe partial visibility produces different performance levels across
demographic groups. Cross-domain alignment does not eliminate these gaps, and
further demographic evaluation is necessary before deployment in high-stakes
applications.

\bibliographystyle{IEEEtran}
\bibliography{references}
\end{document}